\documentclass[journal]{IEEEtran}
\usepackage[T1]{fontenc}
\usepackage{graphicx}
\usepackage{amsmath}
\usepackage{amssymb}
\usepackage{bm}
\usepackage{cite}
\usepackage{multirow}
\usepackage{booktabs}
\usepackage{array}
\DeclareGraphicsExtensions{.pdf,.jpeg,.png}

\DeclareMathOperator*{\argmin}{arg\,min}
\usepackage{capt-of}
\usepackage{cleveref}
\Crefname{figure}{Fig.}{Figs.}
\makeatletter
\g@addto@macro\normalsize{%
  \setlength\abovedisplayskip{4pt plus 1pt minus 1pt}%
  \setlength\belowdisplayskip{4pt plus 1pt minus 1pt}%
  \setlength\abovedisplayshortskip{2pt}%
  \setlength\belowdisplayshortskip{2pt}}
\makeatother

\title{R2DL: Feedforward Motion Compensation for Tendon-Driven Continuum
Manipulators under~Load Using RL-Guided Calibration}

\author{Jonghyun Kang$^{*}$, Junhyun Park$^{*}$, Daehyun Kwon, and Minho Hwang$^{\dagger}$%
\thanks{$^{*}$These authors contributed equally. $^{\dagger}$Corresponding author.}%
\thanks{J. Kang, D. Kwon, and M. Hwang are with the Department of Robotics and Mechatronics Engineering, DGIST, Daegu 42988, Republic of Korea (e-mail: \{yuri7579, seromdh, minho\}@dgist.ac.kr).}%
\thanks{J. Park conducted this work with the Department of Robotics and Mechatronics Engineering, DGIST, Daegu 42988, Republic of Korea, and is currently affiliated with the AI Research Lab, DEEPNOID, Seoul, Republic of Korea (e-mail: junhyunpark0507@gmail.com).}}

\usepackage{eso-pic}
\AddToShipoutPictureFG*{\AtPageLowerLeft{\raisebox{16pt}[0pt][0pt]{%
  \makebox[\paperwidth][c]{\scriptsize\shortstack{%
    This work has been submitted to the IEEE for possible publication.\\
    Copyright may be transferred without notice, after which this version may no longer be accessible.}}}}}

\begin{document}
\raggedbottom
\bstctlcite{IEEEexample:BSTcontrol}

\maketitle

\begin{abstract}
Accurate motion control of tendon-driven continuum manipulators is challenging under load due to deformation, friction, and hysteresis.
Calibration using nominal tendon commands may leave desired configurations underrepresented, limiting feedforward accuracy.
Feedback control can correct errors but requires configuration sensing, which can be difficult in surgery.
We propose R2DL, a framework that uses reinforcement learning (RL) to calibrate feedforward motion compensation.
A deep Q-network (DQN) iteratively adjusts tendon commands with backbone-marker feedback.
The DQN policy is trained once at $50$\,g and deployed at $0$, $50$, and $100$\,g to collect configuration--command pairs.
Temporal convolutional networks (TCNs) learn inverse mappings and generate commands from desired-angle histories without runtime pose or tension feedback.
Separate TCNs on a planar 1-DOF manipulator yield mean in-plane tip errors of $1.93$, $1.67$, and $1.62$\,mm at $0$, $50$, and $100$\,g.
At $100$\,g, error is $60$\% lower than with the same TCN architecture trained on nominal-command data.
A separate model conditioned on the known payload achieves mean errors of $1.28$--$2.79$\,mm at unseen static payloads of $20$, $70$, and $120$\,g.
\end{abstract}


\section{Introduction}

Surgical continuum manipulators follow curved natural-orifice paths to endoluminal
targets, enabling minimally invasive procedures without external incisions~\cite{BurgnerKahrs2015Survey,Runciman2019SoftMIS}.
However, friction in the tendon--sheath transmission and joints, together
with backlash, causes hysteresis and complicates accurate positioning.
Identical actuation commands can therefore produce different configurations
depending on motion history~\cite{Do2014Hysteresis}.
External payloads also deform the backbone and alter the
actuation--configuration relationship, causing departures from the nominal
kinematic model~\cite{Rucker2011Statics}.

Approaches to modeling and compensating hysteresis and load-induced
deformation include analytical modeling, pose-feedback control, and learned
feedforward compensation. Analytical approaches describe these effects
using physics-based models~\cite{Baek2022ViOCom,Rucker2011Statics}, but
require system-specific parameter identification and may leave residual
errors from unmodeled nonlinearities.

Feedback-based control can compensate for load-dependent positioning
errors by updating actuation commands using measured robot
configurations~\cite{Ji2021TowardsSC,Zhai2025Kalman}. However, such
approaches require reliable configuration feedback during execution, which
can be difficult to obtain in practical surgical environments.
Marker-based optical tracking is challenging to integrate into endoluminal
procedures. Fiber Bragg grating sensing requires additional
instrumentation~\cite{Shi2017ShapeSensing,FBG_deflection,khan2020pose,Amirkhani2023FBG},
while electromagnetic tracking can be affected by
interference~\cite{franz2014emtracking,sun2023eminterference}. Markerless
vision offers another possibility, but occlusion and estimation errors
remain challenges for reliable pose
feedback~\cite{Park2026Markerless,Hein2025Markerless,zhou2024markerless}.

\begin{figure}[!t]
    \centering
    \includegraphics[width=\linewidth]{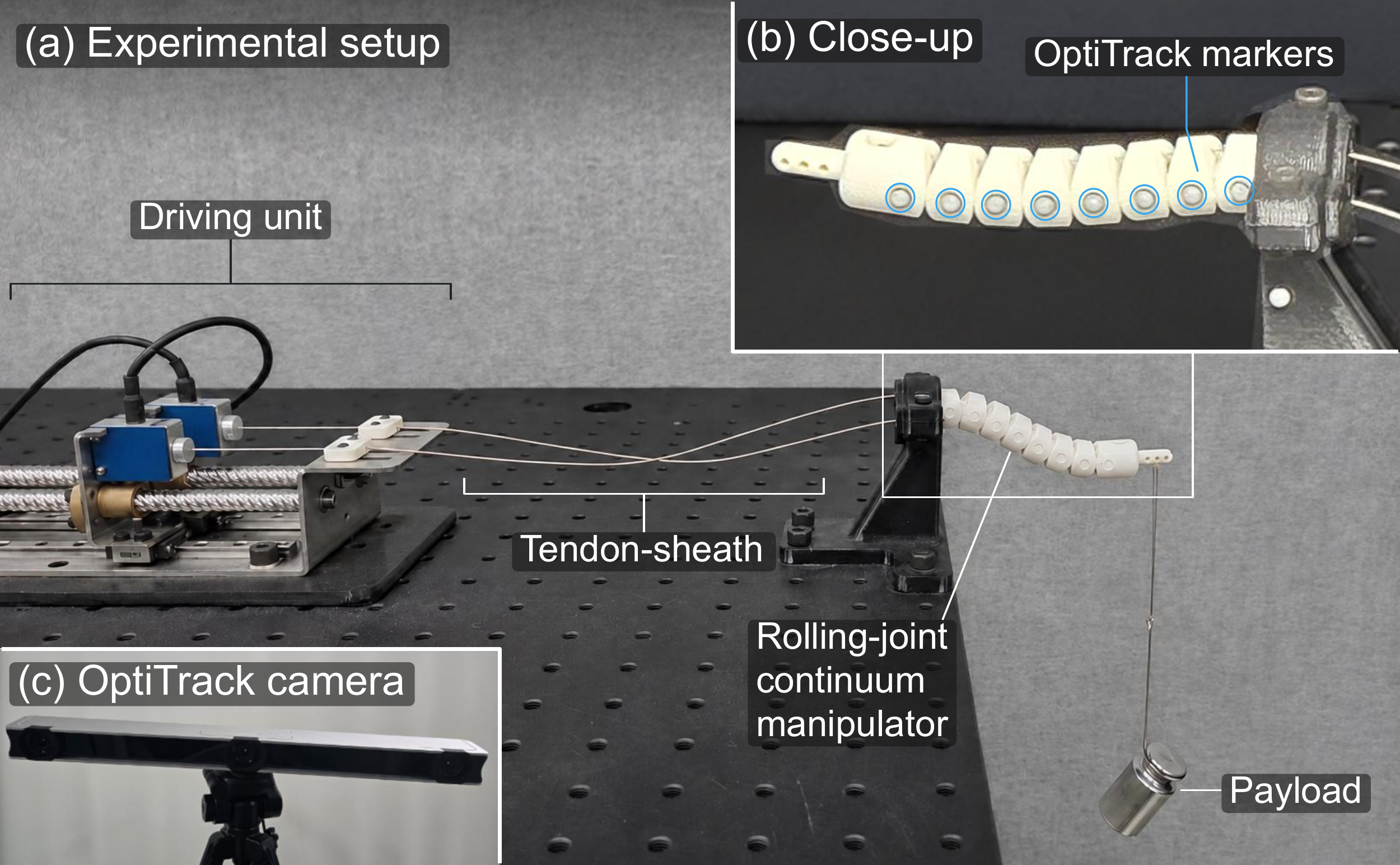}
    \caption{Experimental platform. (a)~Two-tendon 1-DOF rolling-joint
    manipulator with a payload attached to the end-effector. (b)~OptiTrack markers
    attached to the backbone to measure its configuration. (c)~OptiTrack camera.
    The markers and camera support calibration and evaluation; the proposed R2DL
    executes without marker feedback.}
    \label{fig:setup}
\end{figure}

\begin{figure}[t!]
    \centering
    \includegraphics[width=0.68\linewidth]{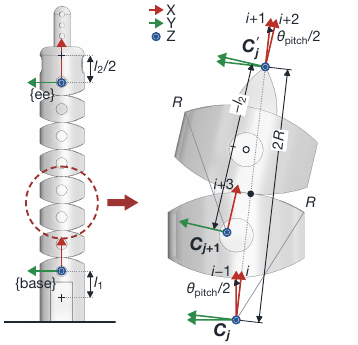}
    \caption{Modified Denavit--Hartenberg frames ($X$: red, $Y$: green,
    $Z$: blue). Frames $i{-}1$ and $i$ share curvature center $C_j$; $i{+}1$ and $i{+}2$
    share $C'_j$, $2R$ away. Frame $i{+}3$ is offset by $-l_2$ along
    $X_{i+2}$ to $C_{j+1}$. The labeled $\theta_{\mathrm{pitch}}/2$
    equals $\theta_j/2$.}
    \label{fig:kinematics}
    \vspace{\floatsep}
    \captionof{table}{MDH parameters for the frame assignment in
    \Cref{fig:kinematics}, where $m$ denotes the total number of frames.
    Frame $m$ is the end-effector frame $\{\mathrm{ee}\}$, $-l_2/2$ from
    $C'_n$.}
    \label{tab:dh_parameters}
    \footnotesize
    \renewcommand{\arraystretch}{1.1}
    \begin{tabular*}{\columnwidth}{@{\extracolsep{\fill}}ccccccccc@{}}
    \hline
    & \multicolumn{8}{c}{Coordinate frame index} \\
    \cline{2-9}
    & $1$ & $\cdots$ & $i$ & $i{+}1$ & $i{+}2$ & $i{+}3$
    & $\cdots$ & $m$ \\
    \hline
    $\alpha_{i-1}$
    & $0$ & $\cdots$ & $0$ & $0$ & $0$ & $0$ & $\cdots$ & $0$ \\
    $a_{i-1}$
    & $l_1$ & $\cdots$ & $0$ & $2R$ & $0$ & $-l_2$
    & $\cdots$ & $-l_2/2$ \\
    $d_i$
    & $0$ & $\cdots$ & $0$ & $0$ & $0$ & $0$ & $\cdots$ & $0$ \\
    $\theta_i$
    & $0$ & $\cdots$ & $\theta_j/2$ & $0$ & $\theta_j/2$
    & $0$ & $\cdots$ & $0$ \\
    \hline
    \end{tabular*}
\end{figure}

Learning-based feedforward compensation offers an alternative by learning
the relationship between robot configurations and actuation commands from
calibration data, removing the need for runtime pose
feedback~\cite{Hwang2020RNNCalib,Park2024Hysteresis_RAL,Cursi2022Backlash,Park2024SAMSA}.
Previous studies have shown that calibration strategies affect compensation
accuracy, including task-specific data collection~\cite{Hwang2020RNNCalib}
and manually corrected targets~\cite{Seita2018Debridement}. Load-dependent
compensation has also been investigated using runtime tendon-tension
measurements~\cite{Yao2025LoadDependent}. The accuracy of learned
feedforward compensation nevertheless depends on whether the calibration
data adequately represent the configurations and corresponding actuation
commands required during execution.

Calibration based on nominal tendon commands records the resulting robot
configurations without using configuration feedback to correct the commands.
We refer to this procedure as passive calibration. Under payload loading,
nominal commands may fail to reach desired configurations against gravity,
leaving the corresponding configuration--command relationships insufficiently
represented in the training data. Load-induced nonuniform bending can also
cause the observed backbone to depart from the nominal kinematic model,
limiting how accurately the observed configuration can be represented by a
nominal bending angle. These limitations motivate the use of feedback to
obtain compensating actuation commands during calibration while retaining
feedforward control during execution.

To address these challenges, we propose R2DL, a learning-based framework for
feedforward motion compensation of tendon-driven continuum manipulators
under load. During calibration, a deep Q-network (DQN) uses backbone-marker
feedback to iteratively adjust tendon displacement commands toward desired
configurations. A single policy trained at $50$\,g is reused without
retraining to collect configuration--command pairs at $0$, $50$, and
$100$\,g. The collected sequences are used to train temporal convolutional
networks (TCNs)~\cite{Bai2018TCN} that learn history-dependent inverse
actuation mappings. During execution, the learned models generate compensated
tendon commands from desired-angle histories without requiring runtime pose
or tendon-tension feedback.

The main contributions are:
\begin{enumerate}
    \item An RL-guided calibration framework for learning feedforward motion
    compensation under payload loading. A DQN policy trained at a single
    payload is reused without retraining across the tested loading conditions
    to collect configuration--command pairs through feedback-guided tendon
    actuation. These data are used to train history-dependent inverse models
    that generate compensated tendon commands without runtime pose or
    tendon-tension feedback.
    \item Experimental characterization and validation on a planar 1-DOF
    continuum manipulator. We compare the configuration coverage and
    nominal-shape consistency of nominal-command and RL-guided calibration
    data, and evaluate the feedforward models trained on these datasets. At
    $100$\,g, R2DL reduces the mean in-plane tip error by $60$\% compared with
    the same TCN architecture trained on nominal-command calibration data. A
    separate model conditioned on the known payload is also evaluated at
    unseen static loads.
\end{enumerate}

\begin{figure}[t!]
    \centering
    \includegraphics[width=\linewidth]{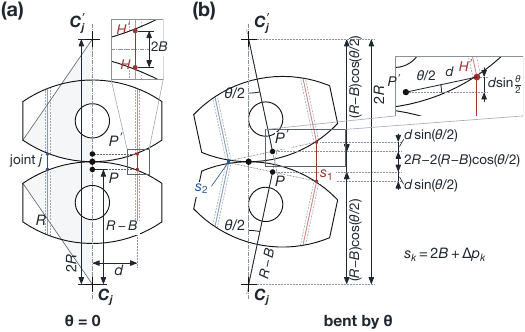}
    \caption{Rolling-joint tendon geometry. (a)~Straight joint:
    $|C_jC'_j|=2R$ and tendon segment length $2B$; $P$ is $R-B$ from
    the curvature center, and $H$ is offset by $d$ from the axis.
    (b)~Bent joint: each link rotates by $\theta/2$.
    Summing length changes over $n$ joints gives Eq.~\eqref{eq:cable_lengths}.}
    \label{fig:wire_driven}
\end{figure}

\section{Manipulator Kinematics and Actuation Model}
\label{sec:kinematics}

We use a planar 1-DOF continuum manipulator as the experimental testbed
for R2DL (\Cref{fig:setup}). This simple planar design facilitates observation
and analysis of payload-induced backbone deformation.
The manipulator consists of seven cycloidal
rolling joints actuated by two antagonistic tendons routed through
flexible sheaths.

For the nominal kinematic model, let $\theta_j$ denote the bend angle of
rolling joint $j$. We use the total bend angle $q$ as the joint-space
variable and assume uniform bending across the $n=7$ joints:
\begin{equation}
q=\sum_{j=1}^{n}\theta_j, \qquad
\theta_j=\theta=\frac{q}{n}\quad (j=1,\dots,n).
\label{eq:joint_angle}
\end{equation}

The modified Denavit--Hartenberg (MDH) frames and parameters are given in
\Cref{fig:kinematics} and \Cref{tab:dh_parameters}. Here, $R=15$\,mm is the
rolling-joint radius. The parameters $l_1=-10$\,mm and $l_2=20$\,mm are the signed
offsets from the base to the first center of curvature and between consecutive
centers, respectively. In the straight configuration, the eight markers are
spaced $10$\,mm apart.

With ${}^{i-1}\bm{T}_i$ denoting the MDH transform defined by the $i$th
column of \Cref{tab:dh_parameters}, the base-to-end-effector transform is
${}^{\mathrm{base}}\bm{T}_{\mathrm{ee}}=\prod_{i=1}^{m}{}^{i-1}\bm{T}_i$.
Marker $\mathrm{M}_0$ is the base origin. For $j=1,\ldots,7$, let
${}^{\mathrm{base}}\bm T_{C'_j}(q)$ denote the cumulative MDH transform
to the frame at $C'_j$, whose local $x$-axis is $X_{i+2}$ in
\Cref{fig:kinematics}. Marker $\mathrm{M}_j$ is offset by $-l_2/2$
along this axis, so its position is
\begin{equation}
\begin{bmatrix}\bm p_j(q)\\1\end{bmatrix}
={}^{\mathrm{base}}\bm T_{C'_j}(q)
\begin{bmatrix}-l_2/2\\0\\0\\1\end{bmatrix},
\qquad \bm p_0=\bm 0.
\label{eq:marker_positions}
\end{equation}
We define the eight-marker forward-kinematics map, including these offsets,
as $\mathrm{FK}(q):=[\bm p_0(q),\ldots,\bm p_7(q)]$, with
$\bm p_{\mathrm{ee}}=\bm p_7$. This map specifies the nominal backbone
shape for the bending angle $q$.

The nominal changes in tendon path length follow from the geometry in
\Cref{fig:wire_driven}:
\begin{equation}
\Delta \ell_{1,2}
= n\left\{
2(R-B)\left(1-\cos\frac{\theta}{2}\right)
\pm 2d\sin\frac{\theta}{2}
\right\},
\label{eq:cable_lengths}
\end{equation}
where $\Delta\ell_1$ and $\Delta\ell_2$ take the upper and lower signs,
respectively. Here $B=0.945$\,mm is the cable-hole step depth and
$d=5.5$\,mm is the radial offset of the tendon hole.

We define $L_k$ as the commanded tendon retraction in millimeters
relative to the straight configuration. Positive $L_k$ denotes pulling
the tendon, and negative $L_k$ denotes paying it out. The nominal command
is therefore $L_{\mathrm{nom},k}=-\Delta\ell_k$, with
$\bm L_0=\bm 0$ at the straight configuration (\Cref{sec:rl_module}).

\section{Limitations of Passive Calibration Under Load}
\label{sec:motivation}

\begin{figure}[t]
    \centering
    \includegraphics[width=\columnwidth]{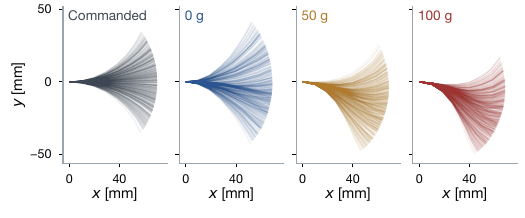}
    \caption{Passive calibration at $0$, $50$, and $100$\,g:
    commanded and observed backbone shapes, showing every twentieth valid state.
    Payload loading shifts observations toward negative $y$.}
    \label{fig:droop_payload}
\par\medskip
\centering\footnotesize
\captionof{table}{Shape consistency of passive calibration data.}
\label{tab:passive_shape}
\renewcommand{\arraystretch}{1.15}
\setlength{\tabcolsep}{3pt}
\begin{tabular*}{\columnwidth}{@{\extracolsep{\fill}}lrrrr@{}}
\toprule
Payload & $\varepsilon_{\mathrm{arc}}$ [mm] & $<1$\,mm & $<2$\,mm & $\varepsilon_{\beta}$ [$^{\circ}$] \\
\midrule
$0$\,g & $1.37\pm0.51$ & $35.62$\% & $86.75$\% & $3.90\pm1.43$ \\
$50$\,g & $2.73\pm0.63$ & $0.13$\% & $14.79$\% & $7.77\pm1.62$ \\
$100$\,g & $3.34\pm0.69$ & $0.00$\% & $4.84$\% & $10.14\pm1.52$ \\
\bottomrule
\end{tabular*}
\par\smallskip
\begin{minipage}{0.97\columnwidth}\footnotesize
Errors are mean$\pm$std in the bending plane. Percentages refer to
$\varepsilon_{\mathrm{arc}}$; $\varepsilon_\beta$ is defined in
Eq.~\eqref{eq:local_bending}. All statistics use valid states.
\end{minipage}
\end{figure}

Passive calibration applies nominal tendon commands and records the resulting
configurations under payloads of $0$, $50$, and $100$\,g, using the same
sequence of $14{,}970$ commanded targets. \Cref{fig:droop_payload} shows
substantial backbone deflection as the payload increases, motivating an
assessment of whether the observed shapes remain consistent with the
nominal kinematic model, which assumes equal bending angles across all
joints.

To quantify this departure, we fit the nominal kinematic model to all eight
measured markers in the bending plane by least squares over the bending
angle $q$. The fitted angle $q_{\mathrm{fit}}$ and the nominal-shape fitting error
$\varepsilon_{\mathrm{arc}}$ are defined as
\begin{equation}
\begin{aligned}
q_{\mathrm{fit}} &= \argmin_q \sum_{i=0}^{7}
\bigl\lVert \bm p_{i,xy}(q)-\bm p_{i,xy}^{\mathrm{obs}}\bigr\rVert_2^2, \\
\varepsilon_{\mathrm{arc}} &= \left[\frac{1}{8}\sum_{i=0}^{7}
\bigl\lVert \bm p_{i,xy}(q_{\mathrm{fit}})-\bm p_{i,xy}^{\mathrm{obs}}
\bigr\rVert_2^2\right]^{1/2}.
\end{aligned}
\label{eq:arc_residual}
\end{equation}
Here $\bm p_{i,xy}(q)$ and $\bm p_{i,xy}^{\mathrm{obs}}$ denote the
model-predicted and measured marker positions in the bending plane,
respectively. The residual $\varepsilon_{\mathrm{arc}}$ is the RMS position
error across all eight markers after fitting $q$.

To quantify local bending-angle deviations, we compute the angle between
adjacent marker segments at the six interior markers. The shortest signed
angular difference between the measured and fitted nominal angles is
$\Delta\beta_i$, with RMS deviation defined as
\begin{equation}
\varepsilon_{\beta}=\left[\frac{1}{6}\sum_{i=1}^{6}
(\Delta\beta_i)^2\right]^{1/2},
\label{eq:local_bending}
\end{equation}
which describes marker-based local bending rather than directly measured
joint rotations.

The mean fitting error increases from $1.37$\,mm at $0$\,g to $2.73$ and
$3.34$\,mm at $50$ and $100$\,g, respectively
(\Cref{tab:passive_shape}). The mean local bending-angle deviation also
increases from $3.90^{\circ}$ to $7.77^{\circ}$ and $10.14^{\circ}$.
These results indicate that payload-induced deformation violates the
equal-bending-angle assumption of the nominal kinematic model.
Consequently, the tendon commands computed using Eq.~\eqref{eq:cable_lengths},
which relies on this assumption, may not produce the desired backbone
shape under load. Learning-based controllers trained on passive calibration
data~\cite{Park2024Hysteresis_RAL,Cursi2022Backlash,Park2024SAMSA,Yao2025LoadDependent}
may therefore lack examples of the compensating commands required to reach
the desired shapes under load, limiting their ability to learn load compensation.

To address these limitations, we propose the R2DL framework, which combines
feedback-guided data collection with feedforward learning for load compensation.

\section{R2DL Framework}
\label{sec:r2dl}

\begin{figure*}[t!]
    \centering
    \includegraphics[width=\textwidth]{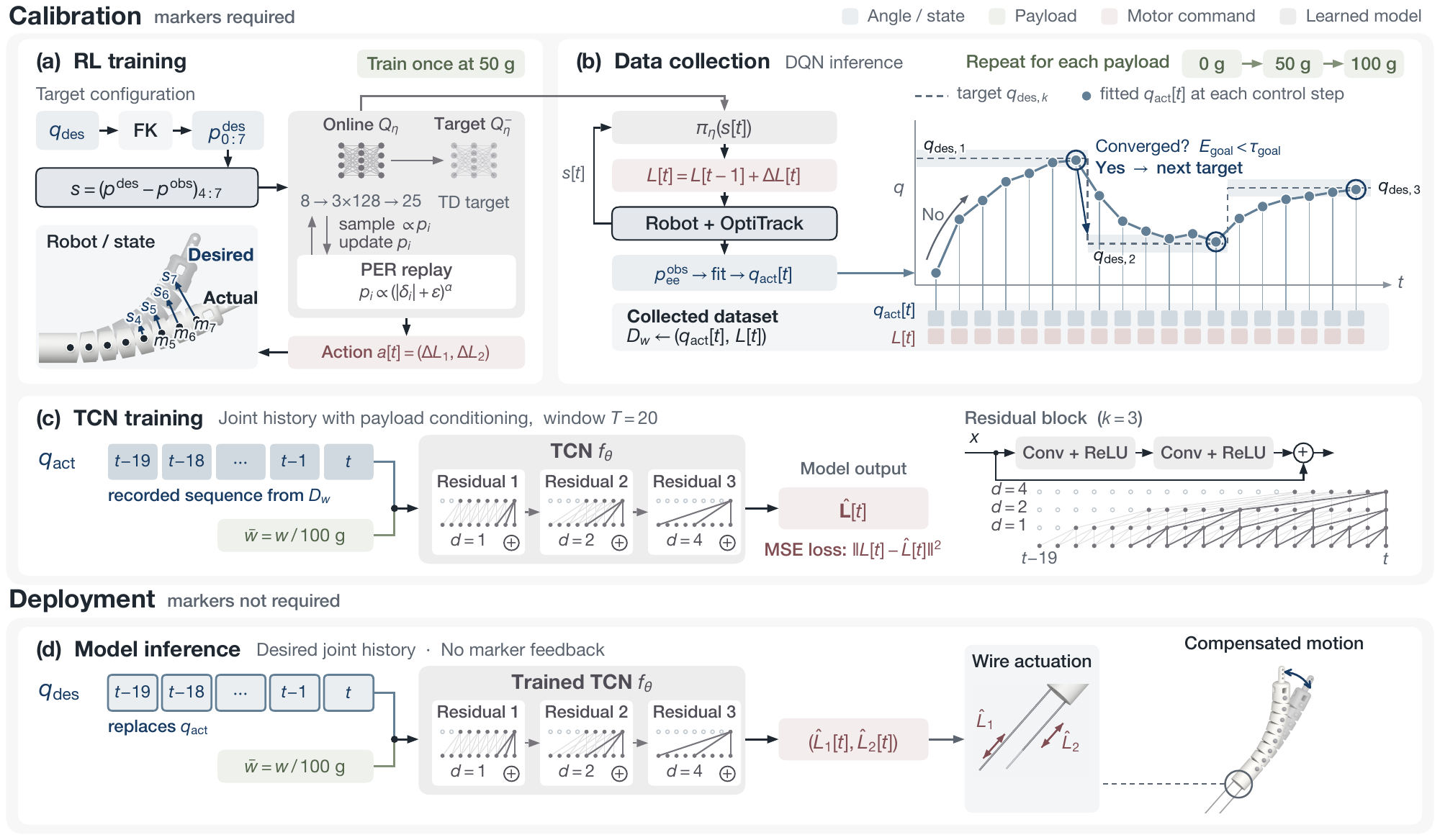}
    \caption{R2DL pipeline with payload conditioning for unseen loads.
    (a)~DQN feedback uses distal-marker errors and an all-marker reward.
    (b)~Each control step provides a fitted bending angle and tendon commands.
    (c)~A TCN learns commands from angle histories and payload.
    (d)~Deployment uses desired-angle history and a known static payload,
    without marker feedback.}
    \label{fig:pipeline}
\end{figure*}

R2DL combines feedback-guided data collection with feedforward learning
(\Cref{fig:pipeline}). During data collection, the RL policy uses marker feedback to reduce the error
between measured and target marker positions. The collected data are used to train a
feedforward model that predicts tendon commands from desired-angle history
and a known payload.

\subsection{Feedback-Guided Data Collection}
\label{sec:rl_module}

For a target angle $q_{\mathrm{des}}$, the nominal marker positions are
$\bm p_{0:7}^{\mathrm{des}}=\mathrm{FK}(q_{\mathrm{des}})$.
A DQN~\cite{Mnih2015DQN} observes the in-plane position errors of the
four distal markers:
\begin{equation}
\bm s=[\Delta\bm p_{4,xy}^{\mathsf T},\ldots,\Delta\bm p_{7,xy}^{\mathsf T}]^{\mathsf T}
\in\mathbb R^8,
\label{eq:state}
\end{equation}
where $\Delta\bm p_{i,xy}=\bm p_{i,xy}^{\mathrm{des}}-\bm p_{i,xy}^{\mathrm{obs}}$.
The action increments the two tendon retraction commands
$\bm L=(L_1,L_2)$, expressed in millimeters:
\begin{equation}
\mathcal A=\{-2\delta_L,-\delta_L,0,\delta_L,2\delta_L\}^{2},
\qquad \Delta\bm L[t]\in\mathcal A.
\label{eq:action_space}
\end{equation}
Let $\pi_{\boldsymbol\eta}$ denote the policy trained at $50$\,g, with network
parameters $\boldsymbol\eta$. During data collection, it selects the command
increment from the current observation,
$\Delta\bm L[t]=\pi_{\boldsymbol\eta}(\bm s[t])\in\mathcal A$.
The command is updated as
$\bm L[t+1]=\operatorname{clip}(\bm L[t]+\Delta\bm L[t])$, where
$\operatorname{clip}$ restricts the commands to the prescribed tendon-displacement limits.
The reward uses the weighted position error across all eight markers:
\begin{equation}
E_{\mathrm{pos}}=\sum_{i=0}^{7}\omega_i
\|\bm p_{i,xy}^{\mathrm{des}}-\bm p_{i,xy}^{\mathrm{obs}}\|_2,
\label{eq:reward_pos}
\end{equation}
\begin{equation}
r=
\begin{cases}
-E_{\mathrm{pos}}+R_{\mathrm{goal}}, & E_{\mathrm{goal}}<\tau_{\mathrm{goal}},\\
-E_{\mathrm{pos}}, & \text{otherwise}.
\end{cases}
\label{eq:reward}
\end{equation}
By penalizing position errors at individual markers along the backbone,
this reward encourages the policy to correct load-induced shape
deformation and bring the measured backbone toward the target shape.
The weights $\omega_i$ are larger for distal markers.
The goal is reached when the unweighted error
$E_{\mathrm{goal}}=\sum_i\|\bm p_{i,xy}^{\mathrm{des}}-\bm p_{i,xy}^{\mathrm{obs}}\|_2$
is below $\tau_{\mathrm{goal}}$. An episode ends when
this condition is met or after $T_{\max}$ steps. The policy trained
under a $50$\,g payload is reused without retraining to collect feedforward
training data under payloads of $0$, $50$, and $100$\,g.

\subsection{Training Data Construction}

Training data are collected across payload conditions using the same
policy $\pi_{\boldsymbol\eta}$ trained at $50$\,g, without retraining.
Let $w$ denote the payload applied during collection. The policy executes
a predefined target sequence
$\{q_{\mathrm{des},k}\}_{k=1}^{K}$, with target marker positions
$\bm p_{k}^{\mathrm{des}}=\mathrm{FK}(q_{\mathrm{des},k})$.
Collection starts from $\bm L_0$, and commands carry over between targets.
At step $t$ for target $k$, the DQN selects an increment from the preceding
marker observation. We add this increment to the previous tendon displacement
command and clip the result to the displacement limits:
\begin{equation}
\bm L_k[t]=\operatorname{clip}\!\left(
\bm L_k[t-1]+\pi_{\boldsymbol\eta}(\bm s_k[t-1])\right).
\label{eq:collection_command}
\end{equation}
After executing $\bm L_k[t]$, we record the eight marker positions
$\bm p_{k}^{\mathrm{obs}}[t]$. Collection for this target ends at
\begin{equation}
T_k=\min\!\left(\{t\geq1:E_{\mathrm{goal},k}[t]<\tau_{\mathrm{goal}}\}
\cup\{T_{\max}\}\right).
\label{eq:collection_stop}
\end{equation}
The recorded dataset is
\begin{equation}
\mathcal D_w^{\mathrm{raw}}=
\left\{\left(q_{\mathrm{des},k},\bm p_{k}^{\mathrm{obs}}[t],\bm L_k[t]\right)
\right\}_{k=1,\ldots,K;\ t=1,\ldots,T_k}.
\label{eq:raw_collection_data}
\end{equation}
All steps are retained, including intermediate corrections and episodes
that reach the step limit without convergence.

Following the joint-space input convention used in prior learning-based
compensation studies~\cite{Hwang2020RNNCalib,Park2024SAMSA,Park2024Hysteresis_RAL},
we represent the measured configuration by a nominal bending angle.
We obtain this angle by fitting the nominal kinematic model to each
measured end-effector position, yielding $q_{\mathrm{act}}$:
\begin{equation}
q_{\mathrm{act}}\in\argmin_{q\in\mathcal Q}
\|\bm p_{\mathrm{ee}}(q)-\bm p_{\mathrm{ee}}^{\mathrm{obs}}\|_2^2.
\label{eq:q_tip}
\end{equation}
This fit assigns a nominal angle to the measured tip position. Under
nonuniform bending, different backbone shapes can have the same tip
position, so $q_{\mathrm{act}}$ alone cannot determine the individual
joint angles.
We apply the same position-only fitting procedure to passive and RL-guided calibration data to keep the angle-input representation consistent.

The fitted angles and corresponding commands form
$\mathcal D_{\mathrm{R2DL},w}=\{(q_{\mathrm{act},k}[t],\bm L_k[t])\}_{k,t}$.
The TCN takes angle histories as inputs and predicts the corresponding
tendon retraction commands. Length-$T$ windows are formed in execution order.

\renewcommand{\topfraction}{0.65}
\begin{figure}[t]

    \centering
    \includegraphics[width=\columnwidth]{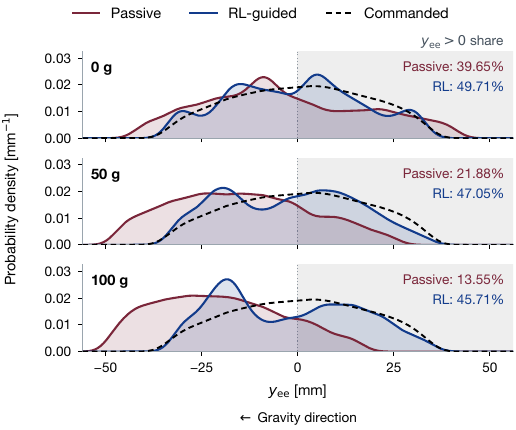}
    \caption{End-effector distributions in
    $\mathcal D_{\mathrm{passive},w}$ and $\mathcal D_{\mathrm{R2DL},w}$
    at $0$, $50$, and $100$\,g (Gaussian KDE; $2.5$\,mm bandwidth).
    Passive denotes nominal-command calibration. RL-guided (RL) denotes marker-guided calibration and includes intermediate corrections. Dashed curves show commanded positions.
    Shading marks the gravity-opposing region; percentages indicate observations
    within it.}
    \label{fig:collection_coverage}

\par\vspace{6pt}

\centering\footnotesize
\captionof{table}{Nominal-shape consistency of passive and RL-guided calibration data.}
\label{tab:supervision}
\renewcommand{\arraystretch}{1.15}
\setlength{\tabcolsep}{2.5pt}
\begin{tabular*}{\columnwidth}{@{\extracolsep{\fill}}lcccc@{}}
\toprule
& \multicolumn{2}{c}{$\varepsilon_{\mathrm{arc}}$ [mm]} & \multicolumn{2}{c}{$\varepsilon_\beta$ [$^{\circ}$]} \\
\cmidrule(lr){2-3}\cmidrule(lr){4-5}
Payload & Passive & RL-guided & Passive & RL-guided \\
\midrule
$0$\,g & $1.37\pm0.51$ & $1.12\pm0.45$ & $3.90\pm1.43$ & $3.36\pm1.02$ \\
$50$\,g & $2.73\pm0.63$ & $2.01\pm0.68$ & $7.77\pm1.62$ & $5.17\pm1.86$ \\
$100$\,g & $3.34\pm0.69$ & $2.37\pm0.78$ & $10.14\pm1.52$ & $6.55\pm2.29$ \\
\bottomrule
\end{tabular*}

\end{figure}
\begin{figure}[t]

    \centering
    \includegraphics[width=\columnwidth]{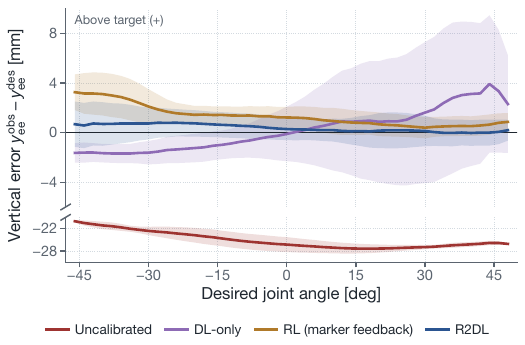}
    \caption{Signed vertical tip error
    $y_{\mathrm{ee}}^{\mathrm{obs}}-y_{\mathrm{ee}}^{\mathrm{des}}$ versus
    desired angle at $100$\,g. Positive errors place the tip above the target.
    Curves and bands show mean$\pm$std over $\pm6^{\circ}$ windows spaced
    $2^{\circ}$ apart, with at least $20$ samples per window.}
    \label{fig:error_by_region}

\end{figure}

\subsection{Feedforward Learning and Deployment}
\label{sec:dl_module}

A TCN~\cite{Bai2018TCN} predicts tendon commands from bending-angle
histories, capturing the temporal dependencies associated with hysteresis.
For each training payload $w$, a TCN $f_{\boldsymbol\theta_{\mathrm{R2DL},w}}$ is trained
on $\mathcal D_{\mathrm{R2DL},w}$ with the mapping
\begin{equation}
\hat{\bm L}[t]=f_{\boldsymbol\theta_{\mathrm{R2DL},w}}\!\left(
q_{\mathrm{act}}[t-T+1:t]\right).
\label{eq:tcn_mapping}
\end{equation}
Here $\hat{\bm L}[t]=[\hat L_1[t],\hat L_2[t]]^{\mathsf T}$
contains the two predicted tendon retractions in millimeters, and $T$ is the input sequence
length. With $\bm X[t]=q_{\mathrm{act}}[t-T+1:t]$, the training loss is
\begin{equation}
\mathcal L_{\mathrm{TCN}}=\frac{1}{|\mathcal B|}\sum_{t\in\mathcal B}
\|\bm L[t]-f_{\boldsymbol\theta_{\mathrm{R2DL},w}}(\bm X[t])\|_2^2.
\label{eq:tcn_loss}
\end{equation}
For unseen-payload evaluation, a separate payload-conditioned TCN
$f_{\boldsymbol\theta_{\mathrm{R2DL}}}$ is trained on
$\bigcup_w\mathcal D_{\mathrm{R2DL},w}$ using the same prediction loss:
\begin{equation}
\hat{\bm L}[t]=f_{\boldsymbol\theta_{\mathrm{R2DL}}}(\bm X[t],\bar w),
\qquad \bar w=\frac{w}{100\,\mathrm{g}}.
\label{eq:conditioned_mapping}
\end{equation}
The normalized payload $\bar w$ is concatenated to each angle in the
input history. Each window contains data from one payload.
At deployment, desired-angle histories $q_{\mathrm{des}}[t-T+1:t]$ replace
the fitted-angle histories used during training.
\label{sec:payload_conditioning}
The history buffer starts with $T$ copies of the first desired angle, and
predicted commands are clipped to the same limits before execution.
The model requires no runtime marker observations.

\section{Experimental Setup and Evaluation}
\label{sec:experiments}

This section describes the experimental setup and the data collection and
training procedures for the compared methods. It also defines the protocol
and metrics used to evaluate tracking performance at trained and unseen payloads.

\subsection{Experimental Setup}
\label{sec:experimental_setup}
We use the planar 1-DOF manipulator introduced in Section~\ref{sec:kinematics}
to establish a testbed for collecting training data, training the learning-based
methods, and evaluating hysteresis compensation under payload loading.
Dynamixel XM430-W210-R motors control tendon length through screw-driven
linear stages that convert rotary motion into linear displacement.
An OptiTrack V120:Trio measures marker positions at $120$\,Hz
(\Cref{fig:setup}). Eight markers, spaced
$10$\,mm apart in the straight configuration, track the backbone shape. Tip-mounted weights apply gravity
loading in the bending plane toward negative $q$. TCN training uses payloads of $0$, $50$, and $100$\,g; unseen-payload
evaluation uses $20$, $70$, and $120$\,g.
The accompanying video compares loaded motion under uncalibrated actuation,
DL-only, and R2DL.

\begin{figure*}[!t]
    \centering
    \includegraphics[width=\textwidth]{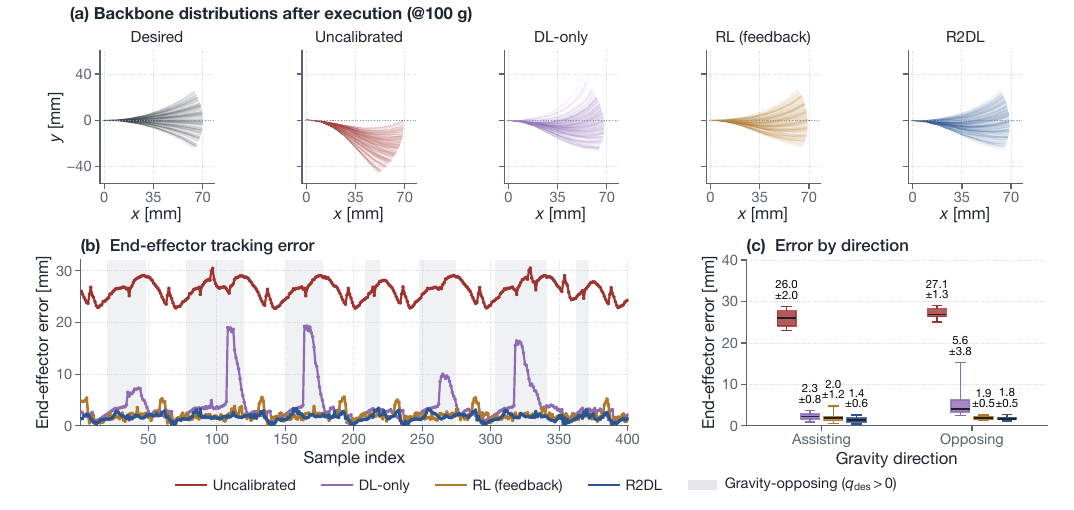}
    \caption{Tracking at $100$\,g. (a)~Backbone distributions.
    (b)~Tip position error over a $400$-sample segment. Shading marks
    gravity-opposing targets ($q_{\mathrm{des}}>0$).
    (c)~Tip errors by gravity direction.
    Boxes show medians and interquartile ranges, whiskers the 5th--95th
    percentiles, and labels mean$\pm$std [mm].}
    \label{fig:joint_sequence}

\end{figure*}

\subsection{Comparison Methods}
\label{sec:comparison_methods}
We compare four methods: uncalibrated actuation, DL-only,
RL feedback control, and R2DL.
Uncalibrated actuation uses the nominal model, while RL updates tendon
commands using marker feedback. DL-only and R2DL predict tendon commands
from desired-angle histories using feedforward TCNs, without runtime
marker feedback.
DL-only follows the angle-history input convention of
prior compensation studies~\cite{Hwang2020RNNCalib,Park2024SAMSA,Park2024Hysteresis_RAL}.
Let $\bm L_{\mathrm{nom}}(q)$ denote the uncalibrated command obtained from
Eq.~\eqref{eq:cable_lengths}.
With $\bm X_{\mathrm{des}}[t]=q_{\mathrm{des}}[t-T+1:t]$,
the comparison methods produce commands as follows:
\begin{equation}
\begin{aligned}
\text{Uncalibrated:}\quad
 &\bm L[t]=\bm L_{\mathrm{nom}}(q_{\mathrm{des}}[t]),\\
\text{DL-only:}\quad
 &\hat{\bm L}[t]=f_{\boldsymbol\theta_{\mathrm{DL},w}}
 (\bm X_{\mathrm{des}}[t]),\\
\text{RL:}\quad
 &\bm L[t+1]=\operatorname{clip}\!\left(
 \bm L[t]+\pi_{\boldsymbol\eta}(\bm s[t])\right),\\
\text{R2DL:}\quad
 &\hat{\bm L}[t]=f_{\boldsymbol\theta_{\mathrm{R2DL},w}}
 (\bm X_{\mathrm{des}}[t]).
\end{aligned}
\label{eq:comparison_inference}
\end{equation}
Training of the RL policy is described in Section~\ref{sec:rl_policy_training},
and training of the DL-only and R2DL TCNs in Section~\ref{sec:tcn_training}.

\subsection{RL Policy Training}
\label{sec:rl_policy_training}
The RL policy ($\pi_{\boldsymbol\eta}(\bm s)$) is trained only at a payload of $50$\,g and is used for both
feedback control and R2DL data collection.
RL policy-training targets are sampled from $\mathcal U(-75^{\circ},75^{\circ})$.
The RL action increment is $\delta_L\approx0.18$\,mm of tendon displacement.
Reward weights are $\omega_{0:7}=(0.5,0.5,0.5,1,1.5,1.5,1.5,1.5)$,
with $\tau_{\mathrm{goal}}=7$\,mm, $R_{\mathrm{goal}}=30$, and $T_{\max}=200$.
The agent uses $\epsilon$-greedy exploration, double DQN
updates~\cite{VanHasselt2016DoubleDQN}, and prioritized
replay~\cite{Schaul2016PER}.

The Q-network has three hidden layers of $128$ ReLU units and $25$ outputs.
It trains for $5000$ episodes using Adam with a learning rate of $10^{-4}$, a replay buffer of
$10^5$ transitions, and importance-weighted Huber loss with transition
width $1$. Replay uses $\alpha=0.6$ and a linearly increasing
$\beta$ from $0.4$ to $1.0$.

\subsection{Feedforward Model Training}
\label{sec:tcn_training}
\label{sec:comparison_data}
At each payload $w\in\{0,50,100\}$\,g, DL-only and R2DL use the same random
sequence of $K=14{,}970$ targets, with
$|q_{\mathrm{des},k+1}-q_{\mathrm{des},k}|\leq3^{\circ}$.
Passive calibration for DL-only applies $\bm L_{\mathrm{nom}}(q_{\mathrm{des},k})$ once
per target and records the resulting configuration and command.
RL-guided calibration for R2DL records both at every correction step of the pretrained RL policy
(Eqs.~\eqref{eq:collection_command}--\eqref{eq:collection_stop}).
Representing each configuration by $q_{\mathrm{act}}$ from
Eq.~\eqref{eq:q_tip} yields
\begin{equation}
\begin{alignedat}{2}
&\mathcal D_{\mathrm{passive},w}\; &&=\left\{\left(q_{\mathrm{act},k},
 \bm L_{\mathrm{nom}}(q_{\mathrm{des},k})\right)\right\}_{k\in\mathcal V_w},\\
&\mathcal D_{\mathrm{R2DL},w} &&=\left\{\left(q_{\mathrm{act},k}[t],\bm L_k[t]\right)
 \right\}_{k=1,\ldots,K;\ t=1,\ldots,T_k},
\end{alignedat}
\label{eq:comparison_datasets}
\end{equation}
where $\mathcal V_w$ indexes valid passive calibration records and $T_k$ is the
number of correction steps for target $k$.

For each payload, DL-only and R2DL train on
$\mathcal D_{\mathrm{passive},w}$ and $\mathcal D_{\mathrm{R2DL},w}$,
respectively, using a chronological $80/20$ training--validation split.
Each sample pairs $q_{\mathrm{act}}[t-T+1:t]$ with its recorded command
$\bm L[t]$.

Both use the loss in Eq.~\eqref{eq:tcn_loss} and identical TCNs:
three residual blocks, each with two causal convolutions, kernel size
$3$, $32$ channels, and ReLU. Dilations $\{1,2,4\}$ yield a receptive
field of $29$ for input history $T=20$; a linear head outputs two tendon
commands. Training uses Adam for $1000$ epochs with initial learning
rate $10^{-4}$ and batch size $64$, selecting the checkpoint with
lowest validation loss.

Unseen-payload evaluation uses a separate R2DL TCN trained on
$\bigcup_w\mathcal D_{\mathrm{R2DL},w}$ with payload conditioning
(Eq.~\eqref{eq:conditioned_mapping}). At deployment, all TCNs map
desired-angle histories $q_{\mathrm{des}}[t-T+1:t]$ to tendon commands
without marker feedback.

\begin{table*}[!t]
\centering\footnotesize
\caption{Trajectory tracking error across methods and payload conditions.}
\label{tab:traj_eval}
\renewcommand{\arraystretch}{0.98}
\setlength{\tabcolsep}{0pt}
\begin{tabular*}{\textwidth}{@{}*{6}{>{\centering\arraybackslash}p{\dimexpr\textwidth/6\relax}}@{}}
\toprule
Method & Payload & $e_{\mathrm{ee}}$ [mm] & $e_{\mathrm{M}}$ [mm] & $\varepsilon_{\mathrm{arc}}$ [mm]  & $\varepsilon_{\beta}$ [$^{\circ}$] \\
\midrule
\multirow{3}{*}{Uncalibrated} & $0$\,g & $10.19 \pm 5.56$ & $4.66 \pm 2.22$ & $1.33 \pm 0.48$ & $3.70 \pm 1.11$ \\
 & $50$\,g & $17.53 \pm 1.90$ & $9.24 \pm 1.14$ & $3.05 \pm 0.54$ & $8.56 \pm 1.15$ \\
 & $100$\,g & $26.59 \pm 1.78$ & $12.79 \pm 1.19$ & $3.37 \pm 0.65$ & $10.47 \pm 1.31$ \\
\midrule
\multirow{3}{*}{DL-only} & $0$\,g & $\underline{1.86 \pm 0.94}$ & $1.73 \pm 0.71$ & $1.30 \pm 0.44$ & $3.30 \pm 1.12$ \\
 & $50$\,g & $2.90 \pm 1.04$ & $3.57 \pm 0.74$ & $2.81 \pm 0.45$ & $7.59 \pm 1.56$ \\
 & $100$\,g & $4.05 \pm 3.27$ & $4.00 \pm 0.76$ & $3.54 \pm 0.48$ & $9.46 \pm 1.74$ \\
\midrule
\multirow{3}{*}{RL} & $0$\,g & $\bm{1.26 \pm 0.51}$ & $\bm{1.02 \pm 0.44}$ & $\bm{1.04 \pm 0.47}$ & $\bm{3.10 \pm 1.00}$ \\
 & $50$\,g & $\bm{1.53 \pm 0.75}$ & $\bm{1.60 \pm 0.60}$ & $\bm{1.65 \pm 0.65}$ & $\bm{4.60 \pm 1.68}$ \\
 & $100$\,g & $\underline{1.96 \pm 0.90}$ & $\bm{2.08 \pm 0.52}$ & $\bm{2.22 \pm 0.57}$ & $\bm{5.89 \pm 1.70}$ \\
\midrule
\multirow{3}{*}{R2DL} & $0$\,g & $1.93 \pm 0.90$ & $\underline{1.63 \pm 0.81}$ & $\underline{1.18 \pm 0.48}$ & $\underline{3.27 \pm 0.97}$ \\
 & $50$\,g & $\underline{1.67 \pm 1.02}$ & $\underline{2.23 \pm 0.82}$ & $\underline{1.85 \pm 0.74}$ & $\underline{5.11 \pm 1.96}$ \\
 & $100$\,g & $\bm{1.62 \pm 0.58}$ & $\underline{2.28 \pm 0.70}$ & $\underline{2.25 \pm 0.67}$ & $\underline{6.02 \pm 1.95}$ \\
\bottomrule
\multicolumn{6}{@{}p{0.84\textwidth}@{}}{\footnotesize Values are mean $\pm$ std.
All methods are evaluated on the same valid steps within each payload.
Bold and underlined entries indicate the lowest and second-lowest mean errors,
respectively, for each payload and metric.}
\end{tabular*}
\par\vspace{10pt}

\centering\footnotesize
\caption{Unseen payload generalization of the payload-conditioned model.}
\label{tab:unseen}
\renewcommand{\arraystretch}{0.98}
\setlength{\tabcolsep}{0pt}
\begin{tabular*}{\textwidth}{@{}*{6}{>{\centering\arraybackslash}p{\dimexpr\textwidth/6\relax}}@{}}
\toprule
Method & Payload & $e_{\mathrm{ee}}$ [mm] & $e_{\mathrm{M}}$ [mm] &
$\varepsilon_{\mathrm{arc}}$ [mm] & $\varepsilon_{\beta}$ [$^{\circ}$] \\
\midrule
\multirow{3}{*}{Uncalibrated} & $20$\,g & $15.33 \pm 2.81$ & $7.66 \pm 1.52$ & $2.27 \pm 0.60$ & $5.98 \pm 1.65$ \\
 & $70$\,g & $24.10 \pm 1.91$ & $11.81 \pm 1.34$ & $3.28 \pm 0.73$ & $9.49 \pm 1.46$ \\
 & $120$\,g & $29.36 \pm 1.74$ & $14.24 \pm 1.21$ & $3.86 \pm 0.71$ & $11.37 \pm 1.33$ \\
\midrule
\multirow{3}{*}{R2DL$^{*}$} & $20$\,g & $\bm{1.28 \pm 0.61}$ & $\bm{1.65 \pm 0.68}$ & $\bm{1.51 \pm 0.56}$ & $\bm{3.76 \pm 1.41}$ \\
 & $70$\,g & $\bm{2.02 \pm 1.02}$ & $\bm{2.20 \pm 0.72}$ & $\bm{2.08 \pm 0.67}$ & $\bm{4.91 \pm 1.89}$ \\
 & $120$\,g & $\bm{2.79 \pm 1.13}$ & $\bm{3.75 \pm 0.81}$ & $\bm{3.00 \pm 0.55}$ & $\bm{7.61 \pm 1.83}$ \\
\bottomrule
\multicolumn{6}{@{}p{0.84\textwidth}@{}}{\footnotesize $^{*}$R2DL results are obtained using Eq.~\eqref{eq:conditioned_mapping}.
Bold entries indicate the lowest mean error for each payload and metric.}
\end{tabular*}
\end{table*}

\subsection{Evaluation Protocol}
\label{sec:evaluation_protocol}
All methods are evaluated on the same unseen trajectory consisting of
$2054$ target angles.
Each method is tested once per payload. At each payload, we compute the
mean and standard deviation over trajectory steps with valid measurements
for every method in the comparison.

We measure tracking errors in the bending plane. End-effector error
$e_{\mathrm{ee}}$ is the distance between the desired and measured tip
positions. Mean-marker error $e_{\mathrm{M}}$ averages the position errors
over all eight markers:
\begin{equation}
\begin{aligned}
e_{\mathrm{ee}}&=\|\bm p_{\mathrm{ee},xy}^{\mathrm{des}}-\bm p_{\mathrm{ee},xy}^{\mathrm{obs}}\|_2,\\
e_{\mathrm{M}}&=\frac{1}{8}\sum_{i=0}^{7}
\|\bm p_{i,xy}^{\mathrm{des}}-\bm p_{i,xy}^{\mathrm{obs}}\|_2.
\end{aligned}
\label{eq:tracking_metrics}
\end{equation}
The fitting angle $q_{\mathrm{fit}}$ is determined by
Eq.~\eqref{eq:arc_residual}. Using the nominal shape computed at
$q_{\mathrm{fit}}$ as the reference, $\varepsilon_{\mathrm{arc}}$ is the
RMS marker-position error in millimeters (Eq.~\eqref{eq:arc_residual}),
and $\varepsilon_\beta$ is the RMS error in the angles between adjacent
marker segments, in degrees (Eq.~\eqref{eq:local_bending}).

\section{Results}
\label{sec:results}

This section compares data distributions from passive and RL-guided calibration. The four methods defined in
Section~\ref{sec:comparison_methods} are then compared by their tracking
errors relative to the desired trajectory at $0$, $50$, and $100$\,g.
R2DL's tracking performance is also evaluated at unseen payloads
($20$, $70$, and $120$\,g).
These tracking evaluations follow the protocol defined in
Section~\ref{sec:evaluation_protocol}.

\subsection{Calibration Data Coverage and Shape Consistency}
\label{sec:calibration_quality}
The datasets $\mathcal D_{\mathrm{passive},w}$ and
$\mathcal D_{\mathrm{R2DL},w}$ were collected to train DL-only and R2DL,
respectively, as described in Section~\ref{sec:comparison_data}.
Passive and RL-guided calibration are compared in terms of their
configuration distributions (\Cref{fig:collection_coverage}) and deviations
from fitted nominal shapes (\Cref{tab:supervision}).

Although $51.63$\% of targets command bending against gravity
($q_{\mathrm{des}}>0$), the percentage of observations from passive calibration in the
gravity-opposing region ($y_{\mathrm{ee}}>0$) decreases with load:
$39.65$, $21.88$, and $13.55$\% at $0$, $50$, and $100$\,g, respectively.
In addition, angles in the passive calibration dataset at $100$\,g reach only $31.95^{\circ}$
despite targets up to $64.98^{\circ}$.
For RL-guided calibration, the corresponding percentages remain closer
to the target distribution at $49.71$, $47.05$, and $45.71$\%
(\Cref{fig:collection_coverage}).

\Cref{tab:supervision} quantifies how closely the measured backbone
matches its fitted nominal shape, using marker-position RMS error
$\varepsilon_{\mathrm{arc}}$ and local bending-angle RMS error
$\varepsilon_\beta$. The two collection methods yield similar errors at
$0$\,g. Both errors increase with payload, but the increase is smaller
for RL-guided calibration. At $100$\,g, passive calibration yields
$3.34$\,mm and $10.14^{\circ}$, compared with $2.37$\,mm and
$6.55^{\circ}$ for RL-guided calibration. Thus, RL-guided observations
remain more consistent with the nominal bending model under load.

\subsection{Trajectory Tracking Evaluation}
\label{sec:traj_eval}

This subsection evaluates uncalibrated actuation, RL, DL-only, and R2DL
on the same unseen random trajectory of $2{,}054$ target angles, following
the protocol in Section~\ref{sec:evaluation_protocol}.

R2DL achieves a mean end-effector error ($e_{\mathrm{ee}}$) of
$1.62$--$1.93$\,mm across $0$, $50$, and $100$\,g without runtime marker
feedback. This is comparable to the $1.26$--$1.96$\,mm achieved by RL, which uses
marker feedback during execution (\Cref{tab:traj_eval}). DL-only performs
similarly to R2DL at $0$\,g, but the mean $e_{\mathrm{ee}}$ increases
with payload: $1.86$, $2.90$, and $4.05$\,mm at $0$, $50$, and $100$\,g,
respectively. At $100$\,g, R2DL achieves $1.62$\,mm, reducing the mean
error by $60$\% relative to DL-only.

Both RL and R2DL reduce the nominal-shape errors
$\varepsilon_{\mathrm{arc}}$ and $\varepsilon_\beta$ relative to
uncalibrated actuation, with RL consistently lower than R2DL
(\Cref{tab:traj_eval}). Although RL and R2DL achieve similar
end-effector accuracy, RL produces backbone shapes closer to the fitted
nominal model.

Comparing tracking errors by target direction shows that R2DL provides
the largest improvement over DL-only for gravity-opposing targets
(\Cref{fig:error_by_region,fig:joint_sequence}).
In \Cref{fig:error_by_region}, DL-only errors vary more widely when
$q_{\mathrm{des}}>0$. The mean vertical error also becomes positive,
indicating that the end effector tends to overshoot above the target.
For gravity-opposing targets at $100$\,g, $e_{\mathrm{ee}}$ is
$5.63\pm3.78$\,mm for DL-only and $1.80\pm0.45$\,mm for R2DL
(mean$\pm$std; Fig.~\ref{fig:joint_sequence}(c)).
These results suggest that limitations of passive calibration
contribute to the tracking errors: observations are more sparsely
distributed for positive than negative bending, and deviations from the
nominal shape are larger than for RL-guided calibration
(Section~\ref{sec:calibration_quality}).
With the same TCN architecture used for both methods, these differences
in training-data coverage and shape consistency provide a plausible
explanation for the less accurate mapping learned by DL-only.

\subsection{Unseen Payload Generalization}

\label{sec:unseen}

To evaluate generalization to unseen payloads, a separate R2DL TCN is
trained on the pooled $0$, $50$, and $100$\,g datasets using the
payload-conditioned model in Eq.~\eqref{eq:conditioned_mapping}, as described
in Section~\ref{sec:tcn_training}. Without further training, the model
achieves mean $e_{\mathrm{ee}}$ of $1.28$, $2.02$, and $2.79$\,mm at
$20$, $70$, and $120$\,g, respectively, reducing uncalibrated errors by
$91.6$, $91.6$, and $90.5$\% (\Cref{tab:unseen}).

Across all three unseen payloads, $e_{\mathrm{M}}$,
$\varepsilon_{\mathrm{arc}}$, and $\varepsilon_\beta$ are also lower than
for uncalibrated actuation. The lower $e_{\mathrm{M}}$ indicates improved
tracking across the backbone, while the lower shape residuals indicate
closer agreement with the fitted nominal shape.

\section{Conclusions}

This study identified limitations of passive calibration under
payload loading: observations become sparse in the gravity-opposing
region and deviate further from the nominal shape. R2DL addresses these
limitations through RL-guided calibration, which provides broader
coverage and greater nominal-shape consistency for training a
feedforward compensation model.

The resulting TCN achieved mean end-effector errors of
$1.62$--$1.93$\,mm at $0$, $50$, and $100$\,g, comparable to RL feedback
control without requiring marker feedback during execution. At
$100$\,g, the mean error was $60$\% lower than with DL-only. A separate
payload-conditioned model also achieved $1.28$--$2.79$\,mm at unseen
payloads. These findings demonstrate that RL-guided data collection
can enable accurate feedforward compensation under payload loading,
using feedback during calibration rather than throughout execution.

Validation was limited to a planar 1-DOF manipulator with known static
payloads. Future work will extend the framework to multi-DOF manipulators
and investigate online payload estimation for loads that change during
execution.


{\footnotesize
\begin{thebibliography}{10}
\providecommand{\url}[1]{#1}
\csname url@samestyle\endcsname
\providecommand{\newblock}{\relax}
\providecommand{\bibinfo}[2]{#2}
\providecommand{\BIBentrySTDinterwordspacing}{\spaceskip=0pt\relax}
\providecommand{\BIBentryALTinterwordstretchfactor}{4}
\providecommand{\BIBentryALTinterwordspacing}{\spaceskip=\fontdimen2\font plus
\BIBentryALTinterwordstretchfactor\fontdimen3\font minus
  \fontdimen4\font\relax}
\providecommand{\BIBforeignlanguage}[2]{{%
\expandafter\ifx\csname l@#1\endcsname\relax
\typeout{** WARNING: IEEEtran.bst: No hyphenation pattern has been}%
\typeout{** loaded for the language `#1'. Using the pattern for}%
\typeout{** the default language instead.}%
\else
\language=\csname l@#1\endcsname
\fi
#2}}
\providecommand{\BIBdecl}{\relax}
\BIBdecl

\bibitem{BurgnerKahrs2015Survey}
J.~Burgner-Kahrs \emph{et~al.}, ``Continuum robots for medical applications: A
  survey,'' \emph{IEEE Trans. Robot.}, vol.~31, no.~6, pp. 1261--1280, Dec.
  2015.

\bibitem{Runciman2019SoftMIS}
M.~Runciman \emph{et~al.}, ``Soft robotics in minimally invasive surgery,''
  \emph{Soft Robot.}, vol.~6, no.~4, pp. 423--443, 2019.

\bibitem{Do2014Hysteresis}
T.~N. Do \emph{et~al.}, ``Hysteresis modeling and position control of
  tendon-sheath mechanism in flexible endoscopic systems,''
  \emph{Mechatronics}, vol.~24, no.~1, pp. 12--22, 2014.

\bibitem{Rucker2011Statics}
D.~C. Rucker \emph{et~al.}, ``Statics and dynamics of continuum robots with
  general tendon routing and external loading,'' \emph{IEEE Trans. Robot.},
  vol.~27, no.~6, pp. 1033--1044, 2011.

\bibitem{Baek2022ViOCom}
D.~Baek \emph{et~al.}, ``{ViO-Com}: Feed-forward compensation using
  vision-based optimization for high-precision surgical manipulation,''
  \emph{IEEE Robotics and Automation Letters}, vol.~7, no.~1, pp. 263--270,
  2022.

\bibitem{Ji2021TowardsSC}
G.~Ji \emph{et~al.}, ``Towards safe control of continuum manipulator using
  shielded multiagent reinforcement learning,'' \emph{IEEE Robot. Autom.
  Lett.}, vol.~6, no.~4, pp. 7461--7468, 2021.

\bibitem{Zhai2025Kalman}
Y.~Zhai \emph{et~al.}, ``Model-based control of a continuum manipulator with
  online jacobian error compensation using {Kalman} filtering,'' \emph{Cyborg
  and Bionic Systems}, vol.~6, p. 0339, 2025.

\bibitem{Shi2017ShapeSensing}
C.~Shi \emph{et~al.}, ``Shape sensing techniques for continuum robots in
  minimally invasive surgery: A survey,'' \emph{IEEE Trans. Biomed. Eng.},
  vol.~64, no.~8, pp. 1665--1678, 2017.

\bibitem{FBG_deflection}
Y.~Chitalia \emph{et~al.}, ``Towards fbg-based shape sensing for micro-scale
  and meso-scale continuum robots with large deflection,'' \emph{IEEE Robotics
  and Automation Letters}, 2020.

\bibitem{khan2020pose}
F.~Khan \emph{et~al.}, ``Pose measurement of flexible medical instruments using
  fiber bragg gratings in multi-core fiber,'' \emph{IEEE Sensors Journal},
  vol.~20, no.~23, pp. 14\,009--14\,018, 2020.

\bibitem{Amirkhani2023FBG}
G.~Amirkhani \emph{et~al.}, ``Design and fabrication of a fiber {B}ragg grating
  shape sensor for shape reconstruction of a continuum manipulator,''
  \emph{IEEE Sensors J.}, vol.~23, no.~12, pp. 12\,915--12\,929, 2023.

\bibitem{franz2014emtracking}
A.~M. Franz \emph{et~al.}, ``Electromagnetic tracking in medicine---a review of
  technology, validation, and applications,'' \emph{IEEE Transactions on
  Medical Imaging}, vol.~33, no.~8, pp. 1702--1725, 2014.

\bibitem{sun2023eminterference}
M.~Sun \emph{et~al.}, ``Analysis of influence of surgical instruments on
  accuracy of magnetic navigation system for craniofacial surgery robots,''
  \emph{Computer Assisted Surgery}, vol.~28, no.~1, p. 2210744, 2023.

\bibitem{Park2026Markerless}
J.~Park \emph{et~al.}, ``{MarUco}: A markerless {6D} pose estimation framework
  for closed-loop control of surgical continuum manipulators,''
  \emph{arXiv:2602.16365}, 2026.

\bibitem{Hein2025Markerless}
J.~Hein \emph{et~al.}, ``Next-generation surgical navigation: Marker-less
  multi-view {6DoF} pose estimation of surgical instruments,'' \emph{Med. Image
  Anal.}, vol. 103, p. 103613, 2025.

\bibitem{zhou2024markerless}
C.~Zhou \emph{et~al.}, ``A markerless 3d tracking framework for continuum
  surgical tools using a surgical tool partial pose estimation network based on
  domain randomization,'' \emph{Advanced Intelligent Systems}, vol.~6, no.~4,
  p. 2300434, 2024.

\bibitem{Hwang2020RNNCalib}
M.~Hwang \emph{et~al.}, ``Efficiently calibrating cable-driven surgical robots
  with {RGBD} fiducial sensing and recurrent neural networks,'' \emph{IEEE
  Robot. Autom. Lett.}, vol.~5, no.~4, pp. 5937--5944, 2020.

\bibitem{Park2024Hysteresis_RAL}
J.~Park \emph{et~al.}, ``Hysteresis compensation of flexible continuum
  manipulator using {RGBD} sensing and temporal convolutional network,''
  \emph{IEEE Robot. Autom. Lett.}, vol.~9, no.~7, pp. 6091--6098, 2024.

\bibitem{Cursi2022Backlash}
F.~Cursi \emph{et~al.}, ``Model learning with backlash compensation for a
  tendon-driven surgical robot,'' \emph{IEEE Robot. Autom. Lett.}, vol.~7,
  no.~3, pp. 7958--7965, 2022.

\bibitem{Park2024SAMSA}
J.~Park \emph{et~al.}, ``{SAM}: Semi-active mechanism for extensible continuum
  manipulator and real-time hysteresis compensation control algorithm,''
  \emph{Int. J. Med. Robot. Comput. Assist. Surg.}, vol.~20, no.~6, p. e70014,
  2024.

\bibitem{Seita2018Debridement}
D.~Seita \emph{et~al.}, ``Fast and reliable autonomous surgical debridement
  with cable-driven robots using a two-phase calibration procedure,'' in
  \emph{Proc. IEEE Int. Conf. Robot. Autom. (ICRA)}, 2018.

\bibitem{Yao2025LoadDependent}
S.~Yao \emph{et~al.}, ``Adaptive load-dependent {Sim2Real} framework for path
  tracking toward tendon-driven continuum robots,'' \emph{IEEE/ASME Trans.
  Mechatronics}, vol.~30, no.~6, pp. 5307--5318, 2025.

\bibitem{Bai2018TCN}
S.~Bai \emph{et~al.}, ``An empirical evaluation of generic convolutional and
  recurrent networks for sequence modeling,'' \emph{arXiv:1803.01271}, 2018.

\bibitem{Mnih2015DQN}
V.~Mnih \emph{et~al.}, ``Human-level control through deep reinforcement
  learning,'' \emph{Nature}, vol. 518, no. 7540, pp. 529--533, 2015.

\bibitem{VanHasselt2016DoubleDQN}
H.~van Hasselt \emph{et~al.}, ``Deep reinforcement learning with double
  {Q}-learning,'' in \emph{Proc. AAAI Conf. Artif. Intell. (AAAI)}, 2016, pp.
  2094--2100.

\bibitem{Schaul2016PER}
T.~Schaul \emph{et~al.}, ``Prioritized experience replay,'' in \emph{Proc. Int.
  Conf. Learn. Represent. (ICLR)}, 2016.

\end{thebibliography}
}
\end{document}